\documentclass{l4dc2027}
\usepackage{times}
\usepackage[T1]{fontenc}
\usepackage{booktabs,microtype,amsfonts}
\usepackage{amsmath,amssymb}
\usepackage{algorithm}
\usepackage{algorithmic}
\usepackage{wrapfig}
\usepackage{caption}

\makeatletter
\@ifundefined{assumption}{\newtheorem{assumption}{Assumption}}{}
\@ifundefined{proposition}{}{}
\@ifundefined{lemma}{\newtheorem{lemma}{Lemma}}{}
\@ifundefined{theorem}{\newtheorem{theorem}{Theorem}}{}
\@ifundefined{problem}{\newtheorem{problem}{Problem}}{}
\makeatother
\LinesNumbered

\title[Tensorized Anytime Coverage Planning]
{Tensorized Anytime Coverage Planning for Dubins Vehicles}

\author{%
    \Name{Xiong Xiong}
    \Email{xiong.xiong@polimi.it}\\
    \addr Politecnico di Milano, Milan, Italy
        \AND
\Name{An T. Le}
\Email{an@robot-learning.de}\\
\addr VinUniversity, Hanoi, Vietnam
and TU Darmstadt, Darmstadt, Germany
    \AND
    \Name{Meng Guo}
    \Email{meng.guo@pku.edu.cn}\\
    \addr Peking University, Beijing, China
}

\begin{document}
\SetAlgoNoEnd
\maketitle

\begin{abstract}
Coverage planning for curvature-constrained vehicles
requires finding collision-free trajectories that cover
target regions under motion constraints.
This is computationally challenging because coverage
often requires long trajectories, while curvature
constraints restrict feasible motion connections.
To address this challenge, this paper proposes a
GPU-accelerated anytime coverage planner for a Dubins
vehicle. The method employs a coverage-state tree with
tensorized Dubins and coverage evaluation, enabling
efficient multilayer expansion to rapidly find feasible
trajectories. Batched joint refinement combines
multi-interval replacement and cross-branch reconnection
to progressively improve trajectory quality.
In partially known environments, the planner supports
online replanning by retaining valid search information
as new obstacles are discovered.
Simulation results demonstrate that the proposed planner
finds feasible coverage trajectories up to $428.1\times$
faster than the fastest corresponding baselines, while
reducing the trajectory length required to achieve $99\%$
coverage by $52.1\%$ and $32.3\%$ in the concave and
warehouse environments, respectively.
\end{abstract}

\begin{keywords}
Coverage path planning, GPU computing, anytime planning,
Dubins vehicle.
\end{keywords}

\vspace{-4pt}

\section{Introduction}
\label{sec:introduction}

Coverage path planning aims to find collision-free
trajectories whose footprints cover a target region,
with applications in surveying, infrastructure
inspection, and precision agriculture
\citep{galceran2013,papaioannou2023,hoffmann2024}.
Minimum-turning-radius constraints complicate
planning~\citep{dubins1957,lewis2017}, while partially
known environments require adaptation to newly
discovered obstacles~\citep{kan2020online,ramesh2024oarp}.
These challenges motivate methods that can rapidly find
feasible coverage trajectories and continuously improve
their quality. Existing studies have explored
approaches to address these requirements.

\vspace{-3pt}
\paragraph{Structured and Online Coverage Planning.}
Cell decomposition and swath-based methods generate
structured coverage paths~\citep{choset2001,mier2023},
while Dubins-based and turn-aware methods account for
turning constraints and transition costs
\citep{lewis2017,krupke2024turn}.
For partially known environments, hex-decomposed planning
generates Dubins-compatible trajectories~\citep{kan2020online},
while OARP-Replan updates coverage plans as obstacles
are discovered~\citep{ramesh2024oarp}.
Although these approaches support coverage
and online adaptation, predefined passes or decompositions
can restrict trajectory choices in complex environments.

\vspace{-3pt}
\paragraph{Sampling-Based Coverage and Inspection Planning.}
Sampling-based methods explore trajectories without
predefining the order of coverage passes.
Existing approaches incorporate coverage into
motion-primitive sampling~\citep{jing2019primitive,englot2012sampling},
use tree-based search for inspection~\citep{bircher2017},
or select inspection viewpoints through RRT*-based
planning and Monte Carlo tree search
~\citep{brandt2025sampling,wang2025uavinspection}.
These methods enable flexible coverage, but
evaluating numerous motions and their
coverage remains computationally expensive.

\paragraph{GPU-Accelerated and Tensorized Motion Planning.}
GPU-based methods accelerate motion planning through
batched computation and collision checking.
Group Marching Tree parallelizes sampling-based search
\citep{ichter2017}, while cuRobo accelerates robot motion
generation \citep{sundaralingam2023}.
Our earlier work Global Tensor Motion Planning (GTMP) organizes planning
operations into GPU tensors over a layered graph
\citep{le2025}, and its anytime extension progressively
improves solution quality \citep{coumar2026anytime}.
However, GTMP cannot be directly applied to coverage planning,
as the additional coverage of each connection depends on
the regions covered by preceding connections.
This introduces a sequential dependency in coverage updates,
requiring the accumulated coverage of each trajectory
to be tracked throughout the search.

\begin{figure}
    \centering
    \includegraphics[width=1\linewidth]{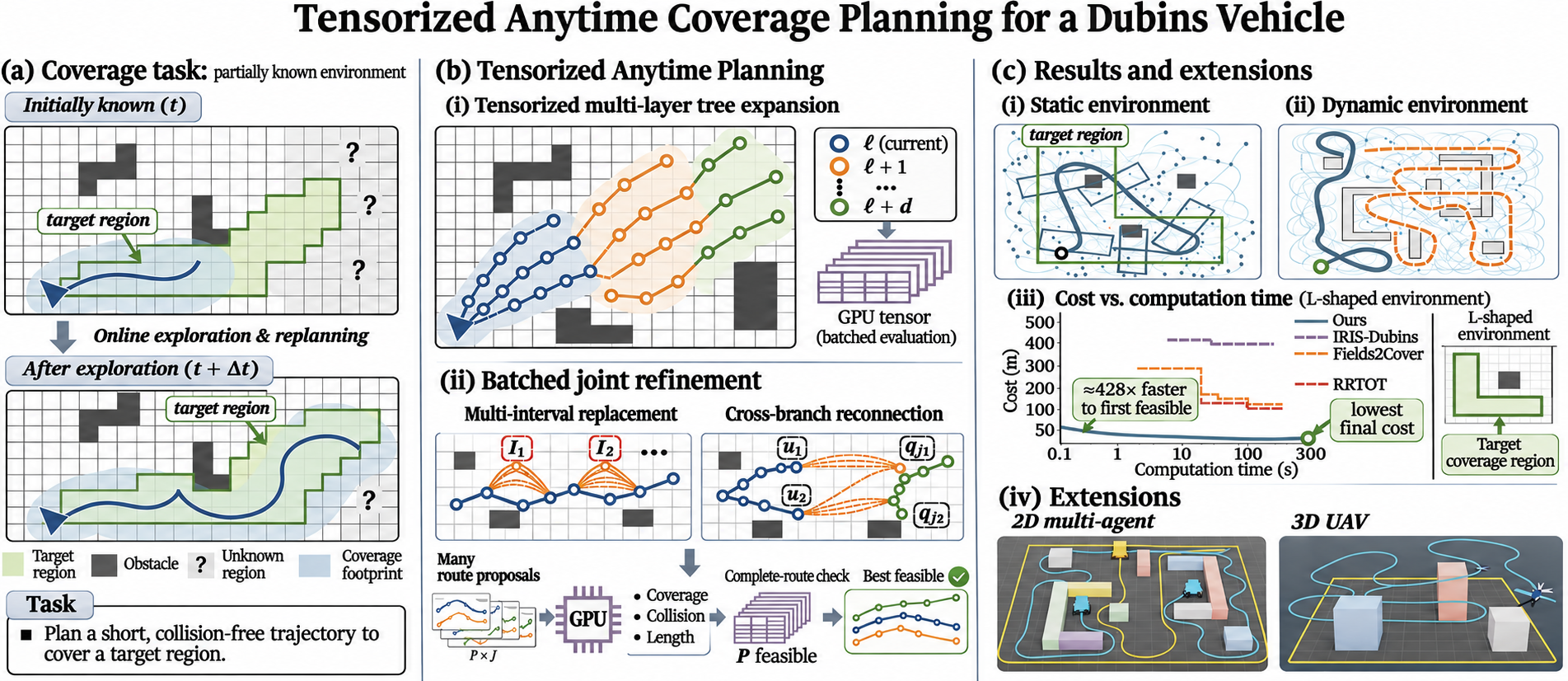}

\caption{Overview of the proposed planner.
(a) Coverage in a partially known environment.
(b) Tensorized anytime planning with batched search and refinement.
(c) Results in different scenarios.}
\label{fig:overview}
\vspace{-14pt}
\end{figure}
\vspace{-10pt}
\subsection{Our Method}
\vspace{-5pt}
 This paper presents a tensorized anytime coverage planner for a
Dubins vehicle. A coverage-state tree is expanded across
multiple layers within a single GPU execution, generating
many new states through batched evaluation of Dubins connections
and footprint coverage. Once a feasible trajectory is
found, batched joint refinement evaluates combinations of interval
replacements and cross-branch reconnections, getting shorter
trajectories that preserve the required coverage. 
Across all evaluated static environments, the planner finds
a feasible trajectory in less than $70$~ms. In the concave
environment, it achieves a $428.1\times$ speedup over the
fastest baseline and reduces the trajectory distance by
$52.1\%$ relative to the best baseline.
In the partially known environment, the planner reduces the coverage distance by $65.6\%$ compared with the best baseline.
Extensions to multi-agent and 3D UAV planning further
show the method's flexibility and potential for
broader applications.

The contributions are twofold.
\textbf{(i) Tensorized multilayer coverage-state search:}
A tensorized GPU framework jointly evaluates Dubins
connections and footprint coverage, expanding multiple
tree layers and generating numerous states within a
single GPU execution.
Coverage is propagated across layers, enabling parallel
exploration despite its sequential dependence.
\textbf{(ii) Batched joint trajectory refinement:}
An iterative batched strategy combines multi-interval
replacements and cross-branch reconnections to generate
and evaluate numerous alternative trajectories in parallel.
By exploring diverse trajectories, the method reduces
the risk of local minima in complex environments,
enabling rapid cost reduction and the discovery of
high-quality feasible trajectories.

% \begin{figure}[t]
%     \centering
%     \includegraphics[width=\linewidth]{figures/framework_new.png}
%     \caption{Overview of the tensorized anytime coverage planner.
%     (a) Coverage task for a Dubins vehicle.
%     (b) GPU-parallel multilayer coverage-state tree expansion.
%     (c) Batched joint route refinement through interval replacement
%     and cross-branch reconnection.}
%     \label{fig:overview}
% \end{figure}

\section{Problem Formulation}
\label{sec:problem}

Consider a Dubins vehicle  in a bounded
workspace~$\mathcal{W}\subset\mathbb{R}^2$.
Let~$\mathcal{O}\subset\mathcal{W}$ denote the currently
observed obstacles, and let
$\mathcal{W}_{\mathrm{target}}\subseteq
\mathcal{W}\setminus\mathcal{O}$
be the region to be covered.
The vehicle state is defined as
$\mathbf{x}\triangleq[p_x,p_y,\theta]^\top\in\mathcal{X}$,
where~$\mathcal{X}$ is the state space,
$(p_x,p_y)$ is the planar position, and
$\theta$ is the heading.
With a fixed speed~$v>0$ and minimum turning
radius~$\rho>0$, the vehicle dynamics are
\begin{equation}
    \dot{\mathbf{x}}=
    \begin{bmatrix}
        v\cos\theta & v\sin\theta & v\kappa
    \end{bmatrix}^{\!\top},
    \qquad
    \kappa\in\mathcal{U}
    \triangleq[-\rho^{-1},\rho^{-1}],
    \label{eq:dynamics}
\end{equation}
where~$\kappa$ is the curvature control input
and~$\mathcal{U}$ is the set of admissible inputs.
Let~$\mathcal{X}_{\mathrm{free}}\subseteq\mathcal{X}$
denote the collision-free state space.
At state~$\mathbf{x}$, the vehicle covers a region
$S(\mathbf{x})$.
At each planning update, let
$\mathbf{x}_0\in\mathcal{X}_{\mathrm{free}}$
be the initial state and
$C_{\mathrm{cov}}\subseteq\mathcal{W}_{\mathrm{target}}$
the target region already covered.
For a trajectory~$\pi:[0,T]\to\mathcal{X}$,
the total covered region is defined as
\begin{equation}
    \xi(\pi)\triangleq
    \mathcal{W}_{\mathrm{target}}\cap
    \left(
    C_{\mathrm{cov}}\cup
    \bigcup_{t\in[0,T]}S(\pi(t))
    \right),
    \label{eq:coverage_operator}
\end{equation}
where~$T$ is the trajectory duration.
The coverage ratio of trajectory~$\pi$ is
$r(\pi)\triangleq
|\xi(\pi)|/|\mathcal{W}_{\mathrm{target}}|$,
where~$|\cdot|$ denotes planar area.
Given a required coverage ratio~$\eta\in(0,1]$,
a trajectory is feasible if it
satisfies dynamics in~\eqref{eq:dynamics}, remains in
$\mathcal{X}_{\mathrm{free}}$, and achieves
$r(\pi)\geq\eta$.

\begin{problem}[Anytime Coverage Planning]
\label{prob:anytime}
In a partially known environment with currently observed obstacles~$\mathcal{O}$, given state $\mathbf{x}_0$ and current coverage $C_{\mathrm{cov}}$, target  region $\mathcal{W}_{\mathrm{target}}$, the goal is to
find a feasible trajectory~$\pi$  to cover $\mathcal{W}_{\mathrm{target}}$ and progressively
minimize its length during execution.
\end{problem}

\section{Tensorized Anytime Coverage Planning}
\label{sec:method}

The proposed planner combines a coverage-state tree with
GPU-based tensor computations to find feasible coverage
trajectories and progressively improve their quality.
Tensorized Dubins and coverage evaluation supports
multilayer tree expansion, while batched joint refinement
improves feasible trajectories through coordinated
modifications. When new obstacles are observed, the same
procedure plans a feasible continuation.
The search is represented by a rooted
tree~$\mathcal{T}\triangleq(\mathcal{V},\mathcal{E})$,
where each edge represents a collision-free Dubins
connection. Each node~$z_i\in\mathcal{V}$ is represented by
$z_i\triangleq(\mathbf{x}_i,\mathcal{C}_i,L(\pi_i))$,
where~$\mathbf{x}_i\in\mathcal{X}_{\mathrm{free}}$
is the vehicle state and~$\mathcal{C}_i$
is the accumulated coverage.
The trajectory from the root to node~$i$ is denoted
by~$\pi_i$, and~$L(\pi_i)$ is its length.
The root is~$z_0\triangleq
(\mathbf{x}_0,\mathcal{C}_0,0)$.

\subsection{Tensorized Coverage-State Tree Search}
\label{sec:search}
\label{sec:batch_expansion}

The coverage-state tree is expanded through batched
Dubins and coverage evaluation, allowing multiple
candidate connections to be evaluated in parallel.
Since feasible coverage trajectories often require
many consecutive connections, the planner further
groups successive expansion layers into a single
GPU execution to accelerate the search.

\paragraph{Tensorized Dubins and Coverage Evaluation.}
\label{sec:dubins_edges}

\begin{wrapfigure}{r}{0.52\columnwidth}
    \vspace{-8pt}
    \centering
    \includegraphics[width=\linewidth]{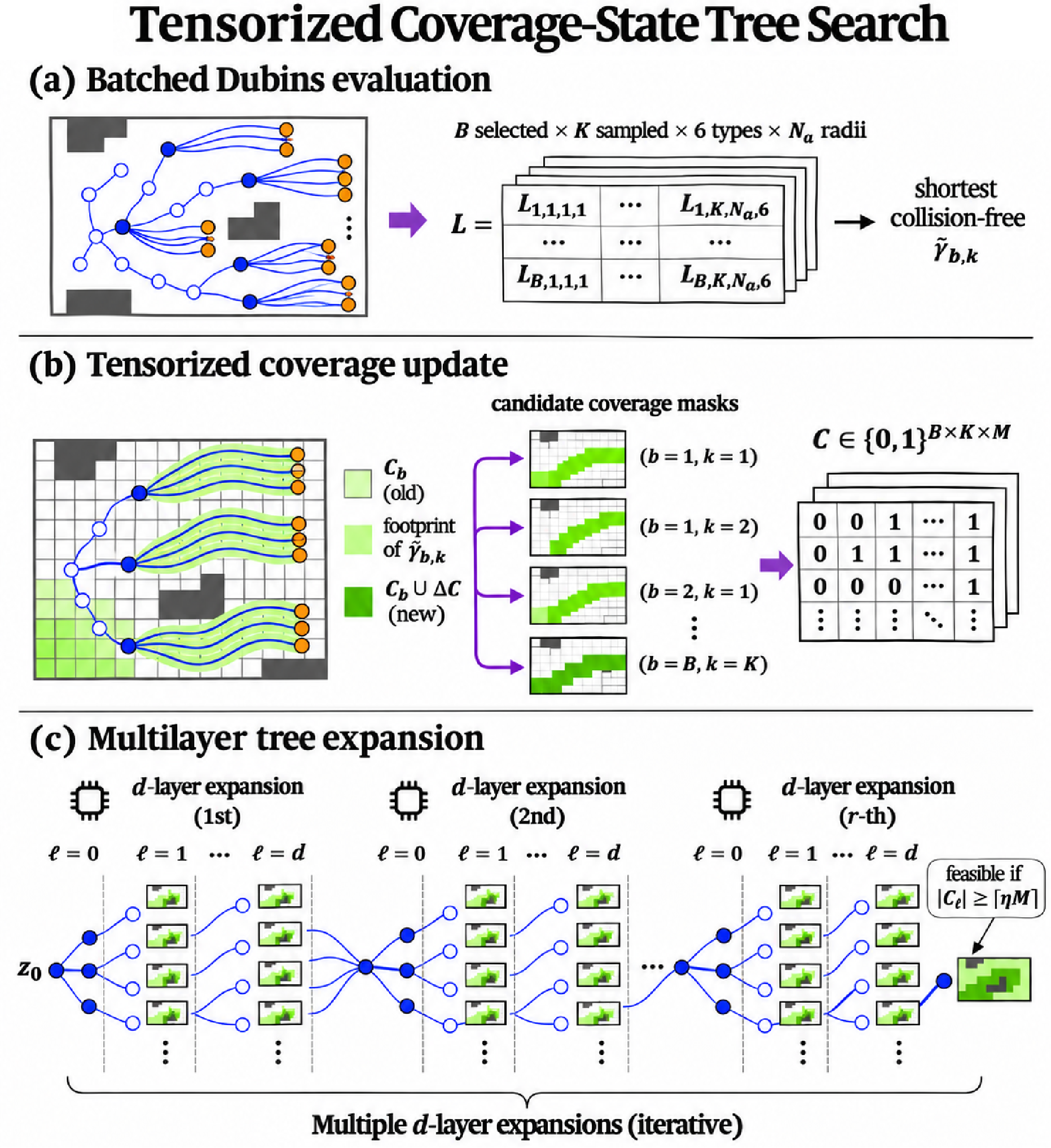}
    \caption{Illustration of tensorized coverage tree search. (a) batched Dubins evaluation,
    (b) tensorized coverage update, and
    (c) multilayer tree expansion.}
    \label{fig:tensorized_expansion}
    \vspace{-18pt}
\end{wrapfigure}

At each tree expansion layer, the planner selects up to~$B$
tree nodes and samples~$K$ states for each selected node.
Each selected node is connected to its sampled states
through Dubins trajectories, forming up to~$BK$
candidate state pairs.
For the~$b$-th selected node~$z_b$, let
$\widetilde{\mathbf{x}}_{b,k}$ denote its~$k$-th
sampled state.
To connect each state pair, the planner considers
the six Dubins path types
$\{\mathrm{LSL},\mathrm{RSR},\mathrm{LSR},
\mathrm{RSL},\mathrm{RLR},\mathrm{LRL}\}$
with~$N_a$ candidate turning radii~$a_r\geq\rho$.
Instead of evaluating these connections individually,
the selected and sampled states are organized into
GPU tensors, allowing the candidate Dubins connections
 to be computed in parallel,
as illustrated in Fig.~\ref{fig:tensorized_expansion}(a).
The resulting trajectory lengths are stored in
a tensor~$\mathsf{L}$:
\begin{equation}
    \mathsf{L}(b,k,r,f)\triangleq
    L(\gamma_{b,k}^{r,f}),
    \qquad
    \mathsf{L}\in
    \mathbb{R}_{\geq0}^{B\times K\times N_a\times6},
    \label{eq:tensorized_dubins}
\end{equation}
where~$\gamma_{b,k}^{r,f}$ denotes the Dubins connection
from the~$b$-th selected node ($b=1,\ldots,B$)
to its~$k$-th sampled state ($k=1,\ldots,K$),
using the~$r$-th turning radius ($r=1,\ldots,N_a$)
and~$f$-th path type ($f=1,\ldots,6$),
and~$L(\cdot)$ denotes the trajectory length.
This allows up to~$6BKN_a$ candidate connections
to be evaluated in parallel.
For each state pair, the shortest collision-free
connection~$\widetilde{\gamma}_{b,k}$ is selected,
while pairs without valid connections are discarded.
Each valid connection extends the existing
trajectory~$\pi_b$, producing
$\widetilde{\pi}_{b,k}\triangleq
\pi_b\circ\widetilde{\gamma}_{b,k}$.

To efficiently compute coverage, the target region is
represented by a regular grid with spacing~$h>0$
and grid points~$\mathcal{G}_h\triangleq
\{c_1,\ldots,c_M\}\subseteq\mathcal{W}_{\mathrm{target}}$.
The number of covered grid points provides a discrete
measure of coverage, while the regular grid structure
is well suited to tensorized computation.
Using the coverage operator in~\eqref{eq:coverage_operator},
the grid-based coverage of trajectory~$\pi$ is defined as
$\widehat{\xi}_h(\pi)\triangleq
\mathcal{G}_h\cap\xi(\pi)$.
The accumulated coverage stored at node~$i$ is therefore
$\mathcal{C}_i\triangleq\widehat{\xi}_h(\pi_i)$.
To evaluate multiple extensions in parallel, the GPU
computes the coverage of each candidate connection and
combines it with the accumulated coverage~$\mathcal{C}_b$
of its selected node through batched tensor operations,
as illustrated in Fig.~\ref{fig:tensorized_expansion}(b):
\begin{equation}
    \mathsf{C}(b,k,m)\triangleq
    \begin{cases}
        1, & c_m\in\mathcal{C}_b
        \cup\xi(\widetilde{\gamma}_{b,k}),\\
        0, & \text{otherwise},
    \end{cases}
    \label{eq:tensorized_coverage_update}
\end{equation}

where~$\mathsf{C}\in\{0,1\}^{B\times K\times M}$
stores the accumulated coverage of all candidate
trajectories.
For each candidate extension~$(b,k)$,
the entries of~$\mathsf{C}(b,k,:)$ indicate which
grid points are covered.
These points form the updated coverage set
$\widetilde{\mathcal{C}}_{b,k}\triangleq
\{c_m\in\mathcal{G}_h:\mathsf{C}(b,k,m)=1\}$.
The resulting node is represented by
$\widetilde{z}_{b,k}\triangleq
(\widetilde{\mathbf{x}}_{b,k},
\widetilde{\mathcal{C}}_{b,k},
L(\widetilde{\pi}_{b,k}))$.
These computations form the
$\mathtt{BatchedEvaluate}$ operation in
Algorithm~\ref{alg:tensorized_anytime}.

\paragraph{Multilayer Tree Expansion.}
\label{sec:tensorized_expansion}
\label{sec:node_sampling}

Coverage trajectories often require complex and winding
paths to cover the target region.
Since each expansion layer extends a trajectory by only
one Dubins connection, many successive layers are
typically needed to find a feasible solution.
Performing these layers separately can introduce
considerable computational overhead.
To accelerate the search, the planner groups~$d$
successive expansion layers into a single GPU execution,
as illustrated in Fig.~\ref{fig:tensorized_expansion}(c).
Within this execution, newly generated nodes are
extended in subsequent layers, while Dubins and
coverage evaluation within each layer is performed
in parallel.
The accumulated coverage is propagated across layers
without recomputing the coverage of existing trajectories.
A trajectory~$\pi_i$ becomes a candidate solution when
$|\mathcal{C}_i|\geq\lceil\eta M\rceil$.

\subsection{Batched Joint Trajectory Refinement}
\label{sec:refinement}
\label{sec:refine}
\label{sec:coordination}

\begin{wrapfigure}{r}{0.52\columnwidth}
    \vspace{-8pt}
    \centering
    \includegraphics[width=\linewidth]{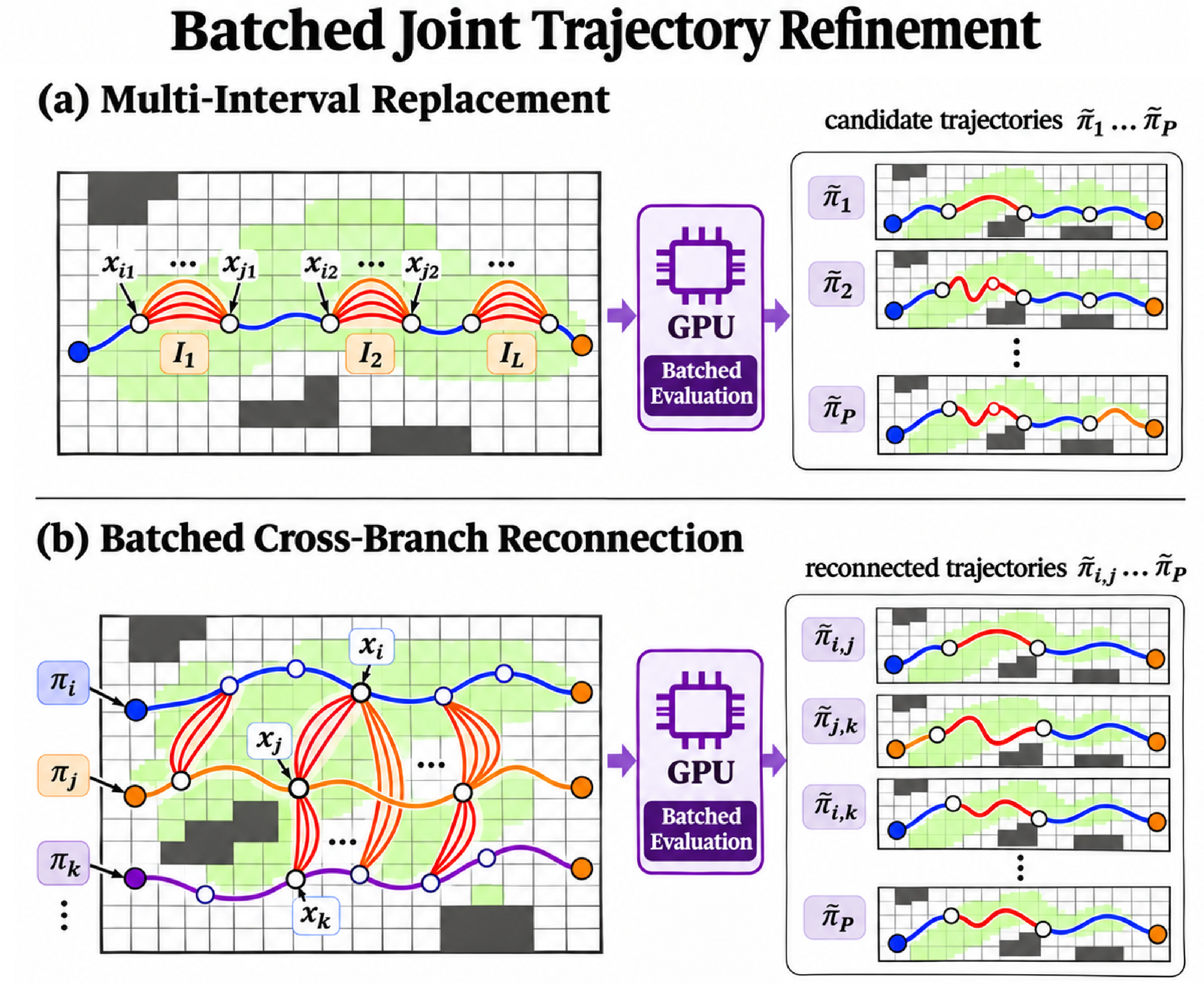}
    \caption{Illustration of batched joint trajectory refinement by parallel computing.
    (a) Multi-interval replacement.
    (b) Batched cross-branch reconnection.}
    \label{fig:refinement}
    \vspace{-18pt}
\end{wrapfigure}

Tree expansion can quickly find feasible trajectories,
but further improving them through expansion alone may
require substantial additional computation.
To improve solution quality more efficiently, the planner
performs batched joint trajectory refinement, which
includes multi-interval replacement and cross-branch
reconnection.
As illustrated in Fig.~\ref{fig:refinement}, both
operations generate multiple candidate trajectory
modifications and evaluate them in parallel on the GPU,
so that shorter feasible trajectories can be found
more efficiently.

\paragraph{Batched Multi-Interval Replacement.}
\label{sec:interval_refinement}

To improve a feasible trajectory, the planner selects
several portions of that trajectory and generates
alternative connections to replace them, as illustrated
in Fig.~\ref{fig:refinement}(a).
Consider~$\pi=\gamma_1\circ\cdots\circ\gamma_{N_\pi}$,
with segment-boundary states
$\mathbf{x}_0,\ldots,\mathbf{x}_{N_\pi}$,
where~$\circ$ denotes trajectory concatenation.
For two selected states~$\mathbf{x}_i$ and
$\mathbf{x}_j$ with~$i<j$, an alternative trajectory
$\beta_n$ is generated to replace the original portion
between them.
Each replacement is constructed either as a direct
Dubins connection or as a short sequence of Dubins
connections through sampled intermediate states.
These replacement candidates are evaluated in batches
using the tensorized Dubins and coverage computations.

Different combinations of replacements on nonoverlapping
trajectory portions generate~$P$ complete candidate
trajectories~$\widetilde{\pi}_1,\ldots,\widetilde{\pi}_P$.
Their accumulated coverage is evaluated in parallel
using the grid-based coverage representation
$\widehat{\xi}_h$, producing a tensor
$\mathsf{C}_{\mathrm{cand}}\in\{0,1\}^{P\times M}$:
\begin{equation}
    \mathsf{C}_{\mathrm{cand}}(p,m)\triangleq
    \begin{cases}
        1, & c_m\in\widehat{\xi}_h(\widetilde{\pi}_p),\\
        0, & \text{otherwise},
    \end{cases}
    \label{eq:batched_trajectory_coverage}
\end{equation}
where~$\mathsf{C}_{\mathrm{cand}}(p,m)=1$ indicates
that the~$m$-th grid point is covered by candidate
trajectory~$\widetilde{\pi}_p$.
To avoid redundant computation, the GPU reuses the
stored coverage of unchanged trajectory portions and
combines it with the coverage of the new replacement
connections in batch form.
Candidate lengths are updated by replacing the lengths
of the modified portions.
Only candidates that are shorter and  satisfy the
collision and coverage constraints are accepted.

\paragraph{Batched Cross-Branch Reconnection.}
\label{sec:cross_branch_refinement}

Multi-interval replacement improves a trajectory locally,
but its modifications are still restricted by the chosen
replacement intervals.
To explore different trajectory structures, the planner
therefore performs batched cross-branch reconnection,
as illustrated in Fig.~\ref{fig:refinement}(b).
Suppose that the search has produced multiple feasible
trajectories~$\pi_1,\ldots,\pi_{N_f}$.
The planner samples~$P$ reconnection proposals by
selecting pairs of trajectories and choosing one
reconnection state on each of them.
For a selected pair~$(\pi_i,\pi_j)$, a prefix from
$\pi_i$ is connected to a suffix from~$\pi_j$ through
a Dubins bridge, producing a new candidate trajectory
\begin{equation}
    \widetilde{\pi}_{i,j}\triangleq
    \pi_i^{\mathrm{pre}}\circ
    \widetilde{\gamma}_{i,j}\circ
    \pi_j^{\mathrm{suf}},
    \label{eq:cross_branch_reconnection}
\end{equation}
where~$\widetilde{\gamma}_{i,j}$ is the Dubins
connection between the selected reconnection states.

\begin{wrapfigure}{r}{0.50\columnwidth}
    \vspace{-8pt}
    \centering
    \small

    \IncMargin{1.5em}
    \SetNlSkip{0.4em}
    \SetAlgoSkip{}
    \SetAlgoInsideSkip{}
    \SetAlCapSkip{2pt}
    \SetInd{0.1em}{0.5em}

    \begin{algorithm2e}[H]
        \SetKwFor{While}{WHILE}{DO}{}
        \SetKwIF{If}{ElseIf}{Else}
            {IF}{THEN}{ELSE IF}{ELSE}{}
        \SetKwInput{KwIn}{INPUT}
        \SetKwInput{KwOut}{OUTPUT}
        \SetKw{KwRet}{RETURN}

        \caption{Tensorized Anytime Coverage Planning}
        \label{alg:tensorized_anytime}

        \KwIn{$z_0,\mathcal{O},\eta,B,K,d$}
        \KwOut{$\pi^{\mathrm{best}}$}

        $\mathcal{T}\gets(\{z_0\},\emptyset)$\;
        $\mathcal{A}\gets\emptyset$,
        $\pi^{\mathrm{best}}\gets\emptyset$\;

        \While{coverage incomplete}{
            \If{new obstacles}{
                Update $\mathcal{O}$\;
                Remove invalid edges and trajectories\;
            }

            $\mathcal{H}\gets
                \mathtt{BatchedExpand}(\mathcal{T},B,K,d)$\;
            $\mathcal{T}\gets\mathcal{T}\cup\mathcal{H}$\;
            $\mathcal{A}\gets\mathcal{A}\cup
                \{\text{feasible trajectories in }\mathcal{H}\}$\;

            \If{$\mathcal{A}\neq\emptyset$}{
                $\mathcal{Q}\gets
                    \mathtt{BatchedRefine}(\mathcal{T},\mathcal{A})$\;
                $\mathcal{A}\gets\mathcal{A}\cup
                    \{\text{feasible trajectories in }\mathcal{Q}\}$\;
                $\pi^{\mathrm{best}}\gets
                    \arg\min_{\pi\in\mathcal{A}}L(\pi)$\;
            }

            \If{execution update}{
                $\pi_{\mathrm{com}}\gets
                    \text{a safe segment of }\pi^{\mathrm{best}}$\;
                Execute $\pi_{\mathrm{com}}$\;
                Update root and coverage;
            }
        }
        \KwRet{$\pi^{\mathrm{best}}$}\;
    \end{algorithm2e}
    \vspace{-28pt}
\end{wrapfigure}

The GPU evaluates these reconnection candidates in
parallel, including their trajectory lengths and
accumulated coverage.
This allows different feasible trajectories to be
recombined efficiently, so the planner can explore
alternatives beyond local segment replacement.
A reconnected trajectory is accepted only if it is
shorter than the previous trajectory  and still
satisfies the collision and coverage constraints.

\subsection{Anytime Planning and Replanning}
\label{sec:anytime}
\label{sec:closed_loop_method}

In partially known environments, the planner executes
a collision-free trajectory segment~$\pi_{\mathrm{com}}$
while continuing to optimize the remaining plan through
tree expansion and batched refinement.
During execution, newly observed obstacles trigger
map updates, and edges that become invalid are removed
from the search tree while the remaining valid edges
are retained.
Once~$\pi_{\mathrm{com}}$ is selected, the root is
updated to the endpoint of $\pi_{\mathrm{com}}$ and the initial coverage
is updated by~$\xi(\pi_{\mathrm{com}})$.
The planner then
repeats this process until the coverage target
is reached.

Algorithm~\ref{alg:tensorized_anytime} summarizes
this process. Starting from the current root~$z_0$
and observed map~$\mathcal{O}$, the planner repeatedly
expands the search tree through~$\mathtt{BatchedExpand}$
and improves feasible trajectories through
$\mathtt{BatchedRefine}$, which performs batched
trajectory replacement and cross-branch reconnection.
The newly generated nodes and their parent edges
are added to the tree.
A segment of the best feasible trajectory is then
committed for execution, after which the search root
is updated and the expansion and refinement process
continues until the coverage target is reached.

\section{Theoretical Analysis}
\label{sec:theory}

This section analyzes the computational complexity
and theoretical guarantees of the proposed planner.
Probabilistic completeness (PC) means that the probability
of finding a feasible trajectory approaches one as
the search continues, while asymptotic optimality (AO)
means that the best feasible trajectory length converges
to the optimal value.

\paragraph{Computational Complexity.}
\label{sec:complexity}

Each expansion layer evaluates up to~$BK$ connections,
considering six Dubins families over~$N_a$ turning radii
and coverage over~$M$ target cells.
Let~$N_s$ denote the maximum number of sampled
configurations per connection and~$P_{\mathrm{gpu}}$
the number of parallel processing units.
Assuming constant-time collision and footprint tests
and ideal parallel execution, a~$d$-layer expansion
block has an estimated time complexity of
$\mathrm{O}(d+dBKN_s(N_a+M)/P_{\mathrm{gpu}})$,
where the first term accounts for the sequential
dependencies between expansion layers.
For batched trajectory refinement, combining the stored
coverage of~$P$ candidate trajectories with at most~$N_\pi$
segments each requires~$\mathrm{O}(PN_\pi M)$ work,
in addition to the batched motion evaluation.
The expansion tensors, stored tree coverage, and refinement
coverage tensors require
$\mathrm{O}(BK(N_a+M)+|\mathcal{V}|M+(N_f+P)M)$
space, excluding temporary evaluation buffers.
These bounds characterize the main batched computations
rather than the total planning time.

\paragraph{Probabilistic Completeness and Asymptotic Optimality.}
\label{sec:theoretical_guarantees}

Since coverage is evaluated on a discrete grid,
the grid resolution affects both PC and AO.
For PC, a sufficiently fine fixed grid is required,
while AO requires progressively finer grids and
motion sampling to approach the continuous optimum.
The following results consider static environments.
Let~$L_n^{\mathrm{best}}$ denote the shortest accepted
trajectory length after~$n$ expansion layers, and~$L^\star$ denote
the optimal feasible trajectory length.
The detailed assumptions and proofs are provided
in supplementary materials.

\begin{theorem}[Probabilistic Completeness]
\label{thm:coverage_pc}
If a robustly feasible trajectory exists, then,
under the conditions in the supplementary materials,
there exists~$h_0>0$ such that for any fixed
grid spacing~$0<h<h_0$,
$\Pr(\text{finds a feasible trajectory}) \to 1$
as~$n\to\infty$.
\end{theorem}

\begin{theorem}[Asymptotic Optimality]
\label{thm:coverage_ao}
Under the conditions in the supplementary,
with increasingly fine coverage grids~$h_j\downarrow0$,
the best feasible trajectory length satisfies
$L_n^{\mathrm{best}}\xrightarrow{\mathrm{a.s.}}L^\star$
as~$n\to\infty$.
\end{theorem}

\label{page:core_end}

\section{Simulation Results}
\label{sec:simulation_new}

The proposed planner is evaluated in static and
partially known environments against multiple baselines,
with additional ablation experiments and extensions
to 2D multi-agent and 3D single-UAV coverage.
Performance is mainly evaluated using the time to find a
feasible trajectory~$t_f$ and the trajectory length
required to achieve~$99\%$ coverage~$L_{99}$.
Anytime performance is evaluated by tracking the
evolution of the best feasible trajectory cost
over computation time.

The simulated Dubins vehicle moves at~$1$~m/s with
a minimum turning radius of~$2$~m and a
$0.90\times0.64$~m body.
Coverage is determined by the coverage footprint,
while collision checking considers the vehicle body.
All experiments require at least~$99\%$ coverage
of the free target region without collisions.
The planner uses a~$0.05$~m coverage grid to evaluate the coverage value.
Experiments run on an Intel Core i9-13900H CPU
and an NVIDIA RTX~4060 Laptop GPU with~$8$~GB
memory.

\subsection{Coverage in Static Environments}
\label{sec:static_new}

\begin{figure}[!ht]
    \centering
    \includegraphics[width=\linewidth]{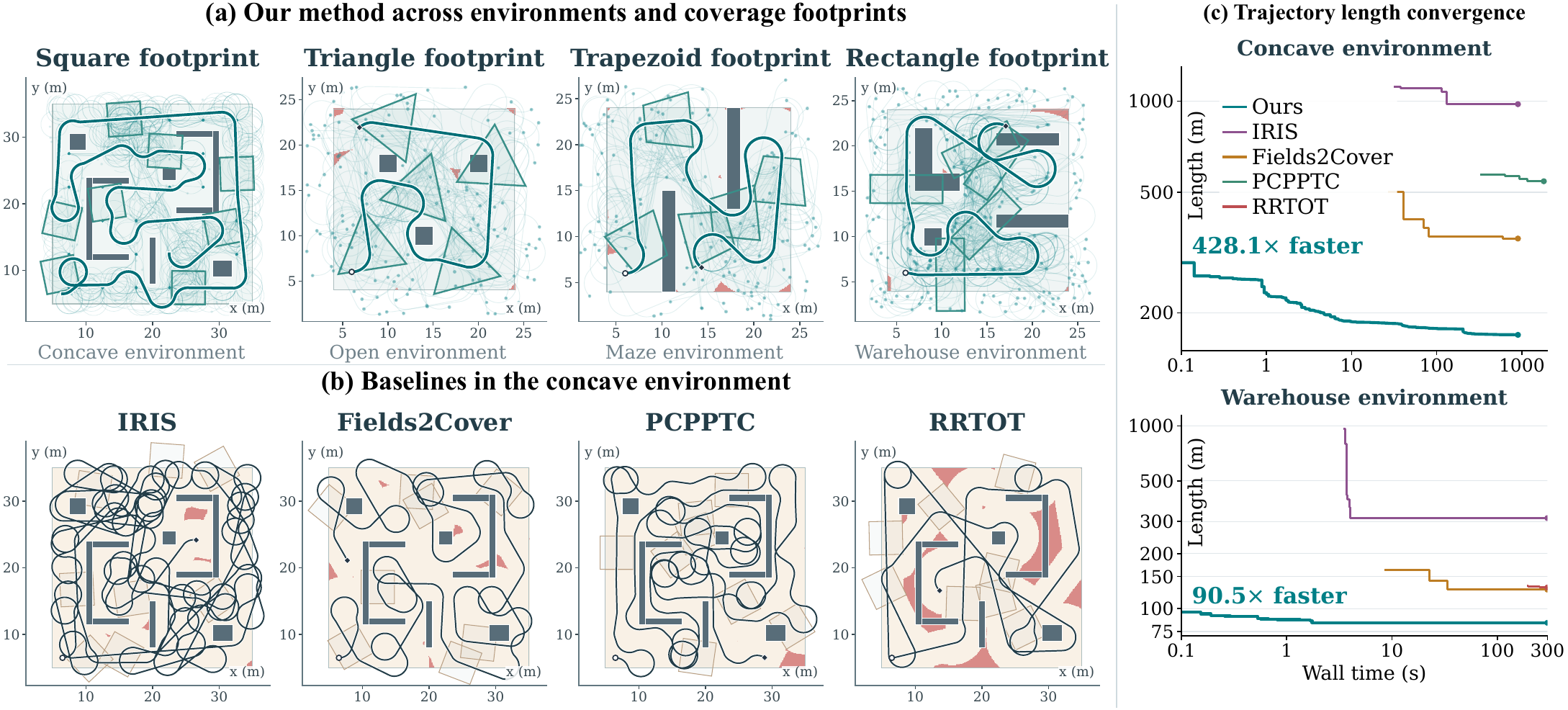}
    \caption{Static coverage experiments.
    (a) Coverage with different coverage footprints.
    (b) Baseline comparison in the concave environment.
    (c) Trajectory-length convergence in the two environments.}
    \label{fig:static_new}
    \vspace{-15pt}
\end{figure}

The static experiments evaluate the planner's ability
to rapidly find feasible trajectories and improve
their quality under different obstacle layouts.
Four scenarios with square, triangular, trapezoidal,
and rectangular coverage footprints are considered.
For quantitative comparison, the proposed planner is
compared with IRIS~\citep{fu2023iris},
Fields2Cover~\citep{mier2023},
RRTOT~\citep{bircher2017}, and
PCPPTC~\citep{krupke2024turn} in two representative
environments: a concave environment with a
$40\times40$~m workspace, target region $[5,35]^2$~m,
and a $5\times5$~m square footprint, and a warehouse
environment with a $3.125\times8$~m rectangular
footprint and target region $[4,24]^2$~m.
Figure~\ref{fig:static_new} presents the resulting
trajectories compared with baselines and trajectory-length convergence.

As shown in Table~\ref{tab:static_new}, the proposed
planner finds feasible trajectories in just\textbf{ $\textbf{39}$~ms}
and \textbf{$\textbf{64}$~ms} in the warehouse and concave environments,
respectively, achieving speedups of
$90.5$ and $428.1\times$ over the fastest
corresponding baselines.
The resulting trajectories also achieve substantially
shorter coverage lengths, reducing $L_{99}$ by
$32.3\%$ in the warehouse environment and $52.1\%$
in the concave environment compared with the shortest
qualifying baselines.
In contrast, both PCPPTC and RRTOT fail to find
feasible trajectories within the time limit in one
of the two environments.

\begin{table}[!ht]
    \centering
    \small
    \setlength{\tabcolsep}{3pt}
    \caption{Comparison of planning time, coverage
    length, and feasibility in the warehouse and
    concave environments.}
    \label{tab:static_new}
    \begin{tabular}{lrrrr@{\hspace{8pt}}rrrr}
        \toprule
        & \multicolumn{4}{c}{Warehouse environment}
        & \multicolumn{4}{c}{Concave environment}\\
        \cmidrule(lr){2-5}\cmidrule(lr){6-9}
        Method
        & $t_f$ (s)$^{\scriptscriptstyle\downarrow}$
        & $L_{99}$ (m)$^{\scriptscriptstyle\downarrow}$
        & Cov. (\%)$^{\scriptscriptstyle\uparrow}$
        & Safe
        & $t_f$ (s)$^{\scriptscriptstyle\downarrow}$
        & $L_{99}$ (m)$^{\scriptscriptstyle\downarrow}$
        & Cov. (\%)$^{\scriptscriptstyle\uparrow}$
        & Safe\\
        \midrule
        Ours
        & $\mathbf{0.039}$ & $\mathbf{83.70}$ & $99.04$ & Yes
        & $\mathbf{0.064}$ & $\mathbf{167.80}$ & $\mathbf{99.02}$ & Yes\\

        IRIS
        & $3.550$ & $237.60$ & $99.07$ & Yes
        & $32.404$ & $964.00$ & $99.01$ & Yes\\

        Fields2Cover
        & $8.639$ & $123.70$ & $\mathbf{99.13}$ & Yes
        & $27.467$ & $350.50$ & $\mathbf{99.02}$ & Yes\\

        PCPPTC
        & $>300$ & --- & --- & No
        & $335.414$ & $488.30$ & $99.01$ & Yes\\

        RRTOT
        & $197.044$ & $128.80$ & $99.07$ & Yes
        & $>900$ & --- & $91.60$ & Yes\\
        \bottomrule
    \end{tabular}
    \par\smallskip
    \begin{minipage}{\linewidth}
        \footnotesize
        $t_f$: time to find a feasible trajectory;
        $L_{99}$: trajectory length required to achieve
        $99\%$ coverage;
        Cov.: coverage percentage.
    \end{minipage}
    \vspace{-15pt}
\end{table}

The trajectory length convergence curves in Fig.~\ref{fig:static_new}(c)
further demonstrate the rapid cost reduction achieved
by the proposed planner.
Most improvements occur during the early planning
stage, with the warehouse trajectory reaching its
final cost within approximately $1.9$~s, while the
concave trajectory continues to improve with further
computation.
These results demonstrate that the planner not only
finds feasible trajectories quickly but also efficiently
improves their quality as computation proceeds.
Furthermore, Fig.~\ref{fig:static_new}(a) shows that
feasible trajectories are obtained across all four
coverage scenarios, including square, triangular,
trapezoidal, and rectangular footprints, demonstrating
the generality of the proposed method across different
footprint geometries and environments.

\subsection{Coverage in Partially Known Environments}
\label{sec:online_new}

\begin{figure}[!ht]
    \centering
    \includegraphics[width=\linewidth]{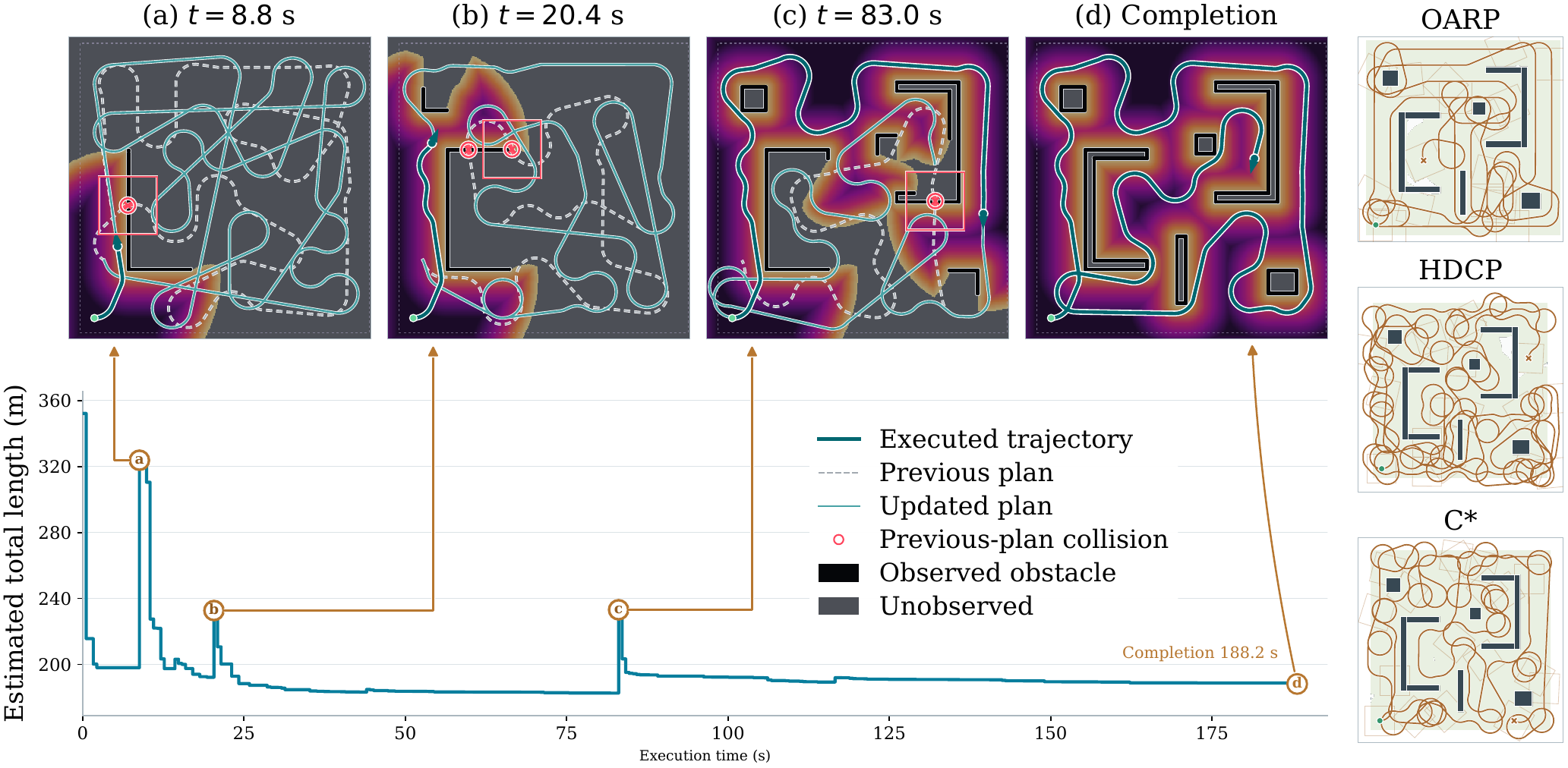}
    \caption{Online coverage in a partially known
environment. Snapshots show the observed maps,
executed trajectories, and previous and updated plans
at selected times. The curve shows the evolution of
the estimated total trajectory length,
while baseline coverage trajectories are shown on the right.}
\label{fig:online_new}
\vspace{-5pt}
\end{figure}

The online experiment evaluates the planner's ability
to maintain executable coverage trajectories as new
obstacles are discovered during motion. Only the outer
layout of the concave environment is initially known.
A $10$~m range sensor updates the observed map every
$0.1$~s, with obstacles occluding regions behind them.
Unlike static planning, online replanning is required
as newly observed obstacles may invalidate parts of
the remaining trajectory.
The planner therefore continuously replans and improves
the unexecuted portion while the vehicle follows its
committed segment, preserving previously completed
coverage.
Figure~\ref{fig:online_new} shows the online replanning
process, the evolution of the estimated trajectory
length, and the resulting coverage trajectories compared with baselines OARP~\citep{ramesh2024oarp},
HDCP~\citep{kan2020online}, and
C*~\citep{shen2026cstar}.

As shown in Table~\ref{tab:online_new}, the proposed
planner completes coverage with an executed trajectory
of $188.20$~m, reducing the coverage distance by
$65.6\%$ compared with the shortest baseline route.
The trajectory achieves $99.02\%$ coverage and passes
the collision checks.
Figure~\ref{fig:online_new} illustrates this execution
by showing the estimated total trajectory length,
computed as the distance already traveled plus the
length of the current remaining plan.
The selected time points at $8.8$,
$20.4$, and $83.0$~s correspond to replanning events,
when newly observed obstacles invalidate parts
of the previous plan and require replanning.
These results demonstrate the effectiveness of the
proposed planner in uncertain environments.
Despite temporary cost increases caused by newly
observed obstacles, batched refinement rapidly
reduces the trajectory length, allowing the final
result to remain close to that obtained in the
static environment.

\begin{table}[!ht]
    \centering
    \begin{minipage}[t]{0.43\linewidth}
        \centering\small
        \caption{Comparison in a partially known environment.}
        \label{tab:online_new}
    \end{minipage}\hfill
    \begin{minipage}[t]{0.54\linewidth}
        \centering
        \makeatletter
        \def\@captype{figure}
        \makeatother
        \caption{Refinement ablation in the concave scene.}
        \label{fig:ablation}
    \end{minipage}
    \par\vspace{-5pt}
    \begin{minipage}[t]{0.43\linewidth}
        \vspace{0pt}\centering\small
        \renewcommand{\arraystretch}{1.3}
        \setlength{\tabcolsep}{2pt}
        \begin{tabular*}{\linewidth}
            {@{\extracolsep{\fill}}lrrr@{}}
            \toprule
            Method & $L_{99}$ (m) & Cov. (\%) & Safe\\
            \midrule
            Ours & $188.20$ & $99.02$ & Yes\\
            OARP & $546.39$ & $99.04$ & Yes\\
            HDCP & $882.70$ & $99.04$ & Yes\\
            C* & $549.50$ & $99.02$ & Yes\\
            \bottomrule
        \end{tabular*}
    \end{minipage}\hfill
    \begin{minipage}[t]{0.54\linewidth}
        \vspace{0pt}\centering
        \includegraphics[width=\linewidth]
        {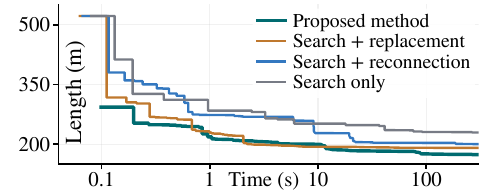}
    \end{minipage}
    \vspace{-5pt}
\end{table}

\subsection{Ablation and Extension}
\label{sec:ablation_extension}

To evaluate the contributions of the individual
components of the proposed planner, an ablation study
compares the complete method with three variants:
search only, search with multi-interval replacement,
and search with cross-branch reconnection.
As shown in Fig.~\ref{fig:ablation}, both refinement
operations accelerate cost reduction compared with
search alone.
Search with replacement achieves nearly the same
initial improvement as the complete method, but
eventually stabilizes at approximately $190$~m.
In contrast, the complete method continues reducing
the trajectory length to approximately $175$~m.
This suggests that replacement alone can become
trapped in local optima, while cross-branch
reconnection enables further improvement by exploring
different trajectory structures.
Together, the two operations provide rapid initial
improvement and better final trajectory quality.

\begin{figure}
    \centering
    \includegraphics[width=1\linewidth]{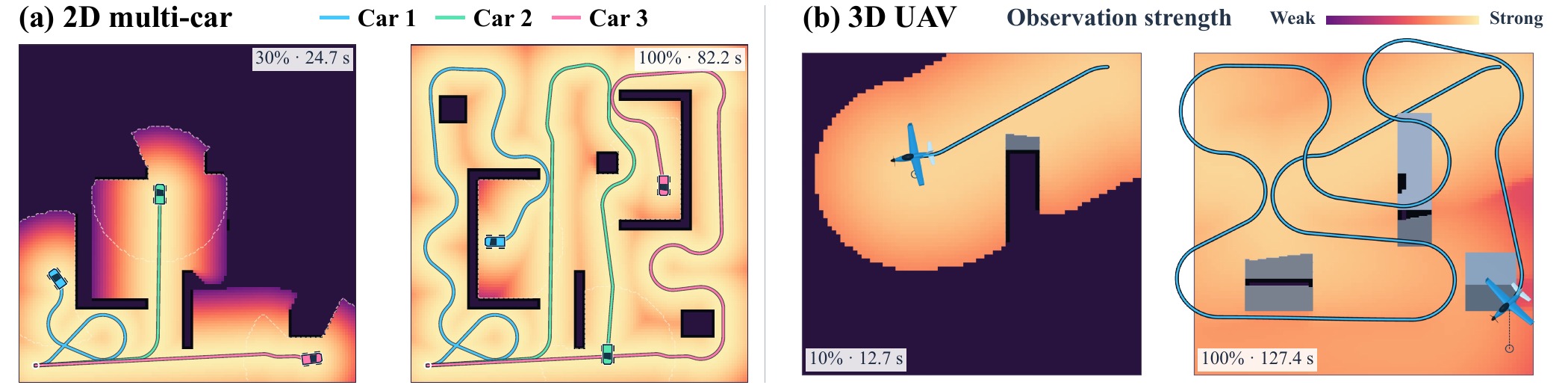}
\caption{Extensions of the proposed method to (a) multi-robot coverage with Dubins vehicles and (b) Coverage by a UAV with three-dimensional motion. }
    \label{fig:extensions}
    \vspace{-10pt}
\end{figure}

To further explore the applicability of the proposed
framework, the planner is extended to 2D multi-agent
coverage and 3D single-UAV coverage, as illustrated
in Fig.~\ref{fig:extensions}.
In the 2D extension, the target region is first
allocated among multiple agents, each of which
performs coverage within its assigned region.
In the 3D extension, the search is performed over
three-dimensional UAV states with curvature constraint, enabling a fixed-wing
UAV to plan spatial coverage trajectories around
volumetric obstacles.
These examples demonstrate the potential of the
proposed framework for multi-agent and
higher-dimensional coverage tasks.

\section{Conclusion}
\label{sec:conclusion}

This paper addressed efficient anytime coverage planning
for Dubins vehicles, where complex coverage trajectories
must be generated and improved under motion constraints.
To address this challenge, a GPU-tensorized coverage-state
tree search was combined with batched joint trajectory refinement.
Simulation results show that the proposed planner
finds feasible trajectories faster, achieves the
required coverage over shorter distances, and
supports efficient online replanning, while
demonstrating generality across different
coverage footprints.
Future work includes further extending the framework
to multi-agent and 3D coverage planning and validating on physical robotics.

\FloatBarrier
\clearpage

\appendix
% Detailed, conditional PC/AO proofs for the supplementary material.
% Place after \appendix in a document defining theorem, lemma,
% definition, assumption and proof environments. Requires amsmath,
% amssymb and an appropriate citation command (e.g., natbib).

\section{Sampling Conditions and Detailed Proofs of the Coverage Guarantees}
\label{app:exploration}

\paragraph{Setting and notation.}
Consider a static planning instance with initial state~$\mathbf{x}_0$, previously covered region~$C_{\mathrm{cov}}$, target region~$D\triangleq\mathcal W_{\mathrm{target}}$, and required coverage ratio~$\eta\in(0,1]$. Assume that~$D$ is bounded, has positive area, and has a boundary of zero area, while~$C_{\mathrm{cov}}\subseteq D$ is measurable. Let~$\mathcal X_{\mathrm{free}}$ denote the collision-free configuration space, and let~$S(\mathbf{x})=\mathbf p+R_\theta S_0$ be the footprint at configuration~$\mathbf{x}=(\mathbf p,\theta)$, where~$S_0\subset\mathbb R^2$ is bounded and closed. For a trajectory~$\pi:[0,T]\to\mathcal X_{\mathrm{free}}$, the accumulated coverage is~$\xi(\pi)\triangleq D\cap(C_{\mathrm{cov}}\cup\bigcup_{t\in[0,T]}S(\pi(t)))$, and its coverage ratio is~$r(\pi)\triangleq|\xi(\pi)|/|D|$. Parameterizing a Dubins trajectory by arclength~$s$ gives~$\mathbf p'(s)=(\cos\theta(s),\sin\theta(s))$ and~$|\theta'(s)|\le\rho^{-1}$ almost everywhere. Define the state distance
\begin{equation}
    d_{\mathcal X}(\mathbf{x},\mathbf{x}')\triangleq
    \max\!\left\{\|\mathbf p-\mathbf p'\|_2,
    \rho\,d_{\mathbb S^1}(\theta,\theta')\right\},
    \label{eq:app_state_metric}
\end{equation}
where~$d_{\mathbb S^1}$ denotes the smaller angular separation. The Dubins dynamics imply~$d_{\mathcal X}(\pi(s),\pi(t))\le|s-t|$. The following guarantees concern continued exploration under this fixed planning instance, as in classical sampling-based planning~\citep{karaman2011}.

\begin{definition}[Robustly Feasible Coverage Trajectory]
\label{def:robust_feasibility}
A feasible finite-length trajectory~$\pi$ is robustly feasible if its clearance~$c_\pi\triangleq\inf_s d_{\mathcal X}(\pi(s),\mathcal X_{\mathrm{free}}^c)$ is positive and there exist~$\delta>0$ and a Jordan-measurable set~$K_\pi\subseteq D$ satisfying
\begin{equation}
    K_\pi=D\quad\text{or}\quad |K_\pi|>\eta|D|,
    \label{eq:robust_coverage_margin}
\end{equation}
such that, for every~$y\in K_\pi\setminus C_{\mathrm{cov}}$, some time~$t_y$ along~$\pi$ satisfies~$B_\delta(y)\subseteq S(\pi(t_y))$. Here~$B_\delta(y)$ is the closed disk centered at~$y$. This definition applies to~$\eta\in(0,1]$; for~$\eta=1$, condition~\eqref{eq:robust_coverage_margin} requires~$K_\pi=D$.
\end{definition}

\begin{assumption}[Persistent Local Exploration]
\label{ass:exploration}
The search includes a local sampling component with range~$r_{\mathrm{exp}}>0$. For any positive-clearance state~$\mathbf{x}$ and nonempty open set~$V$ with~$\overline V\subset\mathcal X_{\mathrm{free}}\cap B_{r_{\mathrm{exp}}}(\mathbf{x})$, there exist a neighborhood~$U$ of~$\mathbf{x}$ and~$p_{U,V}>0$ such that every expansion attempt from a selected node~$z$ whose configuration belongs to~$U$ satisfies
\begin{equation}
    \Pr\!\left(\mathcal S_n(z)\cap V\ne\emptyset
    \mid\mathcal F_n,\,z\text{ selected}\right)\ge p_{U,V},
    \label{eq:local_sampling_probability}
\end{equation}
where~$\mathcal S_n(z)$ is its batch of sampled states and~$\mathcal F_n$ is the history preceding that attempt. Every valid prefix generated by this component is retained with its distinct accumulated coverage and receives infinitely many expansion attempts almost surely. The root remains available at each active resolution. The Dubins evaluator includes radius~$\rho$ and all six Dubins families, including their degenerate cases.
\end{assumption}

\begin{assumption}[Sound and Resolution-Complete Validation]
\label{ass:validation}
Collision checks are sound along complete connections and, through sufficiently fine checks or repeated validation at refined checking resolutions, eventually recognize any positive-clearance connection. Footprint evaluation includes every connection endpoint. The center-based coverage screen uses a threshold~$\eta_{\mathrm{grid}}(h)\in(0,1]$ with~$\eta_{\mathrm{grid}}(h)\to\eta$ as~$h\to0$. Every candidate passing this screen is eventually validated using the conservative certificate~\eqref{eq:appendix_coverage_certificate} and is accepted only if it is collision-free and the certificate reaches~$\eta$. The root is checked at initialization. Refinement does not suspend the scheduled exploration attempts.
\end{assumption}

\paragraph{Conservative coverage certificate.}
Let~$\mathcal G_h$ denote the target grid centers and let~$\mathcal Q_h$ be all square cells of side length~$h$ intersecting~$D$, including boundary cells whose centers lie outside~$D$. For a candidate trajectory~$\sigma$, let~$U(\sigma)$ be the union of footprints at its sampled configurations, so~$U(\sigma)\subseteq\bigcup_t S(\sigma(t))$. Define the remaining target area in cell~$Q$ as~$R_Q\triangleq Q\cap(D\setminus C_{\mathrm{cov}})$, and the certified additional region as
\begin{equation}
    V_h(\sigma)\triangleq
    \bigcup_{\substack{Q\in\mathcal Q_h:\;R_Q\subseteq U(\sigma)}}R_Q.
    \label{eq:app_certified_region}
\end{equation}
A consistent convention for cell boundaries makes the~$R_Q$ disjoint up to zero-area boundaries. The certified coverage ratio is
\begin{equation}
    \underline r_h(\sigma)\triangleq
    \frac{|C_{\mathrm{cov}}|+|V_h(\sigma)|}{|D|}.
    \label{eq:appendix_coverage_certificate}
\end{equation}
Only the remaining target portions that are entirely covered by the sampled footprints contribute to~$V_h(\sigma)$. The center-based screen remains the inexpensive test used during GPU search; the certificate is a sufficient condition for continuous coverage feasibility.

\begin{lemma}[The Coverage Certificate Is Sound]
\label{lem:certificate_soundness}
For any trajectory~$\sigma$ and grid spacing~$h>0$, one has~$\underline r_h(\sigma)\le r(\sigma)$. In particular,~$\underline r_h(\sigma)\ge\eta$ implies that the continuous coverage requirement is satisfied.
\end{lemma}
\begin{proof}
For each cell counted in~\eqref{eq:app_certified_region}, its residual part~$R_Q$ is contained in~$U(\sigma)$. Consequently,~$V_h(\sigma)\subseteq D\cap U(\sigma)\subseteq\xi(\sigma)$. By construction,~$V_h(\sigma)\cap C_{\mathrm{cov}}=\emptyset$, and the definition of~$\xi$ gives~$C_{\mathrm{cov}}\subseteq\xi(\sigma)$. Thus~$C_{\mathrm{cov}}\cup V_h(\sigma)\subseteq\xi(\sigma)$. Taking planar areas yields
\begin{equation}
    |D|\,\underline r_h(\sigma)
    =|C_{\mathrm{cov}}\cup V_h(\sigma)|
    \le |\xi(\sigma)|=|D|\,r(\sigma).
\end{equation}
Since~$|D|>0$, division by~$|D|$ establishes the claimed inequality. The feasibility implication follows immediately. This proof does not depend on the value of~$\eta$ or on how accurately grid-center coverage approximates continuous coverage.
\end{proof}

\begin{lemma}[Short Dubins Connections Approximate Feasible Motion]
\label{lem:dubins_approximation}
Let~$\pi$ be a finite admissible Dubins trajectory with positive clearance. For arbitrary pose tolerance~$\tau>0$ and length tolerance~$\varepsilon>0$, there exist a finite sequence of nonempty open neighborhoods~$U_1,\ldots,U_J\subset\mathcal X_{\mathrm{free}}$ with the following property: for every choice~$\mathbf{x}_i\in U_i$, the planner's shortest valid Dubins connections from~$\mathbf{x}_0$ through~$\mathbf{x}_1,\ldots,\mathbf{x}_J$ are collision-free and form a trajectory~$\sigma$ such that
\begin{equation}
    L(\sigma)<L(\pi)+\varepsilon,
    \qquad
    \sup_{t}\min_{0\le i\le J}
    d_{\mathcal X}(\pi(t),\mathbf{x}_i)<\tau.
    \label{eq:app_dubins_approximation}
\end{equation}
Every required transition also lies within the local sampling range~$r_{\mathrm{exp}}$ of Assumption~\ref{ass:exploration}.
\end{lemma}
\begin{proof}
Let~$L=L(\pi)$. If~$L=0$, the root represents~$\pi$, and the assertion follows without any extension. Otherwise, parameterize~$\pi$ by arclength~$s\in[0,L]$ and fix its positive clearance~$c_\pi$. Choose a partition~$0=s_0<s_1<\cdots<s_J=L$ with increments~$\ell_i=s_i-s_{i-1}\le\ell$. Since~$d_{\mathcal X}(\pi(s),\pi(s'))\le|s-s'|$, every pose on the~$i$-th reference portion lies within distance~$\ell$ of~$\pi(s_{i-1})$. Select~$\ell>0$ small compared with~$c_\pi$, $\tau$, and~$r_{\mathrm{exp}}$; its value fixes the finite number~$J$. Next choose~$a>0$ so small that
\begin{equation}
    2Ja<\varepsilon,
    \qquad
    \ell+(J+2)a<\min\{c_\pi,\tau,r_{\mathrm{exp}}\}.
    \label{eq:app_step_choices}
\end{equation}
Construct reference configurations~$\mathbf q_0=\mathbf{x}_0,\ldots,\mathbf q_J$ successively: from~$\mathbf q_{i-1}$ replay the curvature control of~$\pi$ on~$[s_{i-1},s_i]$ and append a straight motion of length~$a$. The heading of~$\mathbf q_i$ equals that of~$\pi(s_i)$, and the accumulated position displacement satisfies
\begin{equation}
    d_{\mathcal X}(\mathbf q_i,\pi(s_i))\le ia\le Ja,
    \qquad i=0,\ldots,J.
    \label{eq:app_reference_displacement}
\end{equation}
Indeed, replaying the same curvature profile from a state with the same heading translates the original motion without changing its relative geometry, and each appended straight segment adds at most~$a$ to the displacement. We next show that the connection persists for an open set of sampled endpoint configurations; this step is needed because random sampling does not generally hit any prescribed configuration exactly. Replay the~$i$-th original control portion from a state near~$\mathbf q_{i-1}$ and express the desired endpoint, near~$\mathbf q_i$, in the local frame at the end of the replay. The nominal local endpoint is~$(a,0,0)$, while a nearby endpoint is~$(X,Y,\phi)$ with~$X>0$ and~$|\phi|<\pi/2$. Consider the cubic graph~$y=g(x)=Ax^3+Bx^2$ on~$[0,X]$, where
\begin{equation}
    A=\frac{X\tan\phi-2Y}{X^3},\qquad
    B=\frac{3Y-X\tan\phi}{X^2}.
    \label{eq:app_cubic_coefficients}
\end{equation}
Direct substitution gives~$g(0)=g'(0)=0$, $g(X)=Y$, and~$g'(X)=\tan\phi$, so this graph joins the local endpoint configurations with the correct headings. Traversing the graph forward and reparameterizing it at speed~$v$ gives a valid Dubins motion whenever the curvature bound holds. Its curvature and arclength are respectively
\begin{equation}
    \kappa_g(x)=\frac{g''(x)}{(1+g'(x)^2)^{3/2}},
    \qquad L(g)=\int_0^X\sqrt{1+g'(x)^2}\,dx.
    \label{eq:app_cubic_geometry}
\end{equation}
As~$(X,Y,\phi)\to(a,0,0)$, one has~$A,B\to0$ and~$X\to a$. Hence~$\max_{x\in[0,X]}|\kappa_g(x)|\to0$ and~$L(g)\to a$. Therefore, sufficiently small neighborhoods of the reference endpoints admit a forward, curvature-bounded connection of length strictly less than~$\ell_i+2a$: first replay the original curvature for~$\ell_i$, then traverse this cubic connector. Since this is a feasible bounded-curvature path between the same oriented endpoints, the obstacle-free shortest Dubins connection at radius~$\rho$ is no longer than~$\ell_i+2a$. The Dubins characterization guarantees that such a shortest path belongs to one of the six families considered by the evaluator~\citep{dubins1957}. It is not necessary to assume that the particular shortest-path family remains unchanged under endpoint perturbations. To verify collision freedom, choose the finitely many endpoint neighborhoods sufficiently small that any sampled parent~$\mathbf{x}_{i-1}$ satisfies~$d_{\mathcal X}(\mathbf{x}_{i-1},\pi(s_{i-1}))<(i-1)a+\nu$ for some arbitrarily small~$\nu>0$. Every pose on any shortest connection of length at most~$\ell_i+2a$ then satisfies, by the triangle inequality and the arclength bound,
\begin{equation}
    d_{\mathcal X}(\mathbf{x},\pi(s_{i-1}))
    \le(i-1)a+\nu+\ell_i+2a
    \le \ell+(J+1)a+\nu<c_\pi.
    \label{eq:app_connection_clearance}
\end{equation}
Thus every such shortest connection lies inside~$\mathcal X_{\mathrm{free}}$ and has a common positive clearance margin. It passes sufficiently fine collision validation, and the planner's shortest collision-free candidate has length no greater than~$\ell_i+2a$; the same bound shows that this selected connection also remains collision-free. Summing these bounds yields~$L(\sigma)<\sum_{i=1}^J(\ell_i+2a)=L+2Ja<L+\varepsilon$. Finally, any pose~$\pi(s)$ lies at distance at most~$\ell$ from one partition endpoint, whose selected sampled configuration differs from it by at most~$Ja+\nu$. Shrinking the neighborhoods gives~$\sup_s\min_i d_{\mathcal X}(\pi(s),\mathbf{x}_i)\le\ell+Ja+\nu<\tau$. The same bounds ensure~$d_{\mathcal X}(\mathbf{x}_{i-1},\mathbf{x}_i)<r_{\mathrm{exp}}$, uniformly for all endpoint choices in the neighborhoods. This proves~\eqref{eq:app_dubins_approximation} and the local sampling-range claim.
\end{proof}

\begin{lemma}[Fine Grids Preserve Robust Coverage]
\label{lem:coverage_preservation}
Let~$\pi$ be robustly feasible. For every~$\varepsilon>0$, the neighborhoods of Lemma~\ref{lem:dubins_approximation} can be chosen so that every resulting trajectory~$\sigma$ has positive clearance, satisfies~$L(\sigma)<L(\pi)+\varepsilon$, and passes both the center-based screen and the conservative coverage certificate for every sufficiently small~$h>0$.
\end{lemma}
\begin{proof}
Let~$(K_\pi,\delta)$ be the coverage witness from Definition~\ref{def:robust_feasibility}. Since~$S_0$ is bounded, choose~$R>0$ with~$S_0\subseteq B_R(0)$. Fix~$y\in K_\pi\setminus C_{\mathrm{cov}}$ and the reference pose~$\mathbf{x}=\pi(t_y)$ satisfying~$B_\delta(y)\subseteq S(\mathbf{x})$. We first quantify why small pose errors preserve a smaller covered disk. For a nearby configuration~$\mathbf{x}'=(\mathbf p',\theta')$ with~$d_{\mathcal X}(\mathbf{x},\mathbf{x}')<\tau$, the inverse rigid transformations of any~$z\in B_{\delta/2}(y)$ obey
\begin{equation}
\begin{aligned}
    \|R_{-\theta'}(z-\mathbf p')-R_{-\theta}(z-\mathbf p)\|_2 &\le\|\mathbf p'-\mathbf p\|_2
    +(R+\delta/2)d_{\mathbb S^1}(\theta,\theta')\\
    &\le\tau\left(1+\frac{R+\delta/2}{\rho}\right).
\end{aligned}
\label{eq:app_footprint_displacement}
\end{equation}
Choose~$\tau>0$ such that the last expression is smaller than~$\delta/2$. Because the reference disk~$B_\delta(y)$ lies in~$S(\mathbf{x})$, the above bound implies~$B_{\delta/2}(y)\subseteq S(\mathbf{x}')$. Importantly, the same~$\tau$ works for every~$y\in K_\pi\setminus C_{\mathrm{cov}}$; neither the time~$t_y$ nor the target point affects the bound. Apply Lemma~\ref{lem:dubins_approximation} with this pose tolerance and length tolerance~$\varepsilon$. For every such~$y$, some endpoint configuration~$\mathbf{x}_i$ of every resulting trajectory~$\sigma$ is within~$\tau$ of~$\pi(t_y)$. Since endpoint footprints are included in~$U(\sigma)$, we have
\begin{equation}
    B_{\delta/2}(y)\subseteq U(\sigma),
    \qquad y\in K_\pi\setminus C_{\mathrm{cov}}.
    \label{eq:app_preserved_disk}
\end{equation}
Now choose~$h$ such that~$\sqrt{2}h<\delta/2$. For any grid cell~$Q$ intersecting~$K_\pi\setminus C_{\mathrm{cov}}$, select~$y\in Q\cap(K_\pi\setminus C_{\mathrm{cov}})$. Every~$z\in Q$ satisfies~$\|z-y\|_2\le\sqrt{2}h<\delta/2$, hence~$Q\subseteq B_{\delta/2}(y)\subseteq U(\sigma)$. In particular~$R_Q\subseteq U(\sigma)$, so~$Q$ is certified. Every point of~$K_\pi\setminus C_{\mathrm{cov}}$ lies in one of these certified residual cells, which gives~$K_\pi\setminus C_{\mathrm{cov}}\subseteq V_h(\sigma)$. Consequently,
\begin{equation}
    \underline r_h(\sigma)
    \ge\frac{|C_{\mathrm{cov}}\cup K_\pi|}{|D|}
    \ge\eta.
    \label{eq:app_robust_certified}
\end{equation}
It remains to show that the candidate reaches the center-based screening stage. Let~$g_h(\sigma)\triangleq\#(\mathcal G_h\cap\xi(\sigma))/\#\mathcal G_h$ denote the grid-center coverage ratio. By~\eqref{eq:app_preserved_disk}, every target grid center belonging to~$K_\pi$ is either in~$C_{\mathrm{cov}}$ or in a sampled footprint. Hence~$g_h(\sigma)\ge\#(\mathcal G_h\cap K_\pi)/\#\mathcal G_h$. If~$K_\pi=D$, this lower bound equals~$1\ge\eta_{\mathrm{grid}}(h)$. Otherwise, Jordan measurability of~$D$ and~$K_\pi$ implies
\begin{equation}
    \lim_{h\to0}\frac{\#(\mathcal G_h\cap K_\pi)}{\#\mathcal G_h}
    =\frac{|K_\pi|}{|D|}>\eta.
    \label{eq:app_grid_center_limit}
\end{equation}
Since~$\eta_{\mathrm{grid}}(h)\to\eta$, the screen also passes for all sufficiently small~$h$. Choosing~$h_0$ below both the certificate and screening thresholds makes these conclusions hold for every~$0<h<h_0$, uniformly over all endpoints selected from the constructed neighborhoods. The sound certificate and the clearance bound from Lemma~\ref{lem:dubins_approximation} complete the proof.
\end{proof}

\begin{lemma}[Persistent Sampling Reaches the Required Neighborhoods]
\label{lem:almost_sure_discovery}
Under Assumption~\ref{ass:exploration}, the search almost surely generates a trajectory through the finitely many neighborhoods of Lemma~\ref{lem:dubins_approximation} in their prescribed order. If every connection is valid and the resulting trajectories pass screening and validation, one of them is eventually accepted almost surely.
\end{lemma}
\begin{proof}
Let~$\mathbf q_0,\ldots,\mathbf q_J$ be the reference configurations constructed in Lemma~\ref{lem:dubins_approximation}, and let~$U_i$ be corresponding geometric neighborhoods. These neighborhoods may be chosen small enough that~$\overline{U_i}\subset B_{r_{\mathrm{exp}}}(\mathbf q_{i-1})\cap\mathcal X_{\mathrm{free}}$ for~$i=1,\ldots,J$. For each transition, apply Assumption~\ref{ass:exploration} to the reference parent~$\mathbf q_{i-1}$ and the nonempty target open set~$U_i$. It supplies a positive lower bound~$p_i$ on the conditional probability of sampling~$U_i$ whenever the parent lies in a sufficiently small neighborhood of~$\mathbf q_{i-1}$. Because there are only finitely many transitions, the geometric neighborhoods can be shrunk backward from~$U_J$ to~$U_1$ so that this lower bound is valid for every sampled parent used by the construction, without losing the properties of Lemma~\ref{lem:dubins_approximation}. Suppose a retained prefix ending in~$U_{i-1}$ has been generated. Let~$F_{i,m}$ be the event that the first~$m$ expansion attempts of this prefix fail to sample~$U_i$. From the conditional probability bound~\eqref{eq:local_sampling_probability}, iterated conditioning gives
\begin{equation}
    \Pr(F_{i,m}\mid\mathcal F_{\mathrm{birth}})
    \le(1-p_i)^m\xrightarrow[m\to\infty]{}0,
    \label{eq:app_failed_sampling}
\end{equation}
where~$\mathcal F_{\mathrm{birth}}$ is the history when this prefix was first retained. The prefix receives infinitely many attempts almost surely; hence a successor in~$U_i$ is eventually generated with conditional probability one. Lemma~\ref{lem:dubins_approximation} ensures that its selected Dubins connection is collision-free and sufficiently short, so it is a valid retained prefix. Starting from the root and applying this argument inductively for~$i=1,\ldots,J$ shows that the entire finite sequence is reached almost surely. Assumption~\ref{ass:validation} then ensures eventual validation and acceptance whenever the resulting candidate passes its two coverage tests. Independence between samples or between expansion layers is not required.
\end{proof}

\begin{theorem}[Probabilistic Completeness]
\label{thm:coverage_pc}
Under Assumptions~\ref{ass:exploration} and~\ref{ass:validation}, if a robustly feasible trajectory exists, there is~$h_0>0$ such that, for any fixed~$0<h<h_0$,
\begin{equation}
    \Pr(L_{n,h}^{\mathrm{best}}<\infty)\longrightarrow1
    \qquad\text{as }n\to\infty,
    \label{eq:app_pc_statement}
\end{equation}
where~$L_{n,h}^{\mathrm{best}}$ is the shortest accepted length after~$n$ expansion layers at spacing~$h$, taking value~$+\infty$ before the first acceptance.
\end{theorem}
\begin{proof}
Fix a robustly feasible trajectory~$\pi$. Lemma~\ref{lem:dubins_approximation} yields a finite sequence of open endpoint neighborhoods whose Dubins connections have positive clearance. Lemma~\ref{lem:coverage_preservation} provides~$h_0>0$ such that every trajectory generated through those neighborhoods passes both the center-based screen and the conservative certificate for any fixed~$0<h<h_0$. Lemma~\ref{lem:almost_sure_discovery} then implies that, under continued exploration at this resolution, a trajectory through all required neighborhoods is generated almost surely. By Assumption~\ref{ass:validation}, its collision and coverage checks succeed and it is eventually accepted. Let~$T_h$ be the first expansion layer at which a trajectory is accepted; take~$T_h=0$ if the root already passes the checks. The preceding argument proves~$\Pr(T_h<\infty)=1$. The events~$\{T_h\le n\}$ increase to~$\{T_h<\infty\}$; hence, by continuity of probability from below,
\begin{equation}
    \Pr(L_{n,h}^{\mathrm{best}}<\infty)
    =\Pr(T_h\le n)\longrightarrow\Pr(T_h<\infty)=1.
    \label{eq:app_pc_conclusion}
\end{equation}
Thus the search is probabilistically complete for every sufficiently fine fixed coverage grid, with no separate argument required at~$\eta=1$.
\end{proof}

\begin{theorem}[Asymptotic Optimality]
\label{thm:coverage_ao}
Let~$L^\star$ be the infimum of lengths over all continuously feasible trajectories. In addition to Assumptions~\ref{ass:exploration} and~\ref{ass:validation}, suppose that for every~$\varepsilon>0$ there exists a robustly feasible trajectory~$\pi_\varepsilon$ with~$L(\pi_\varepsilon)<L^\star+\varepsilon$. If searches at coverage spacings~$h_j\downarrow0$ are interleaved so that each required level receives infinitely many expansion opportunities, and the shortest accepted trajectory is retained across levels, then
\begin{equation}
    L_n^{\mathrm{best}}\xrightarrow{\mathrm{a.s.}}L^\star
    \qquad\text{as }n\to\infty,
    \label{eq:app_ao_statement}
\end{equation}
where~$L_n^{\mathrm{best}}$ is the shortest accepted length after~$n$ expansion layers across all explored grid levels.
\end{theorem}
\begin{proof}
Fix an arbitrary integer~$k\ge1$. By robust near-optimal approximability, select~$\pi_k$ such that~$L(\pi_k)<L^\star+1/(2k)$. Apply Lemma~\ref{lem:dubins_approximation} with a length tolerance smaller than~$1/(2k)$, and then Lemma~\ref{lem:coverage_preservation}. There exist finite state neighborhoods and~$h_{0,k}>0$ such that every resulting collision-free Dubins trajectory~$\sigma_k$ is accepted by the coverage checks for~$0<h<h_{0,k}$ and obeys
\begin{equation}
    L(\sigma_k)<L(\pi_k)+\frac{1}{2k}<L^\star+\frac{1}{k}.
    \label{eq:app_near_opt_bound}
\end{equation}
Because~$h_j\downarrow0$, choose a resolution level~$j_k$ with~$h_{j_k}<h_{0,k}$. This level receives infinitely many expansion opportunities, including repeated availability of the root and the required prefixes. Lemma~\ref{lem:almost_sure_discovery} and Assumption~\ref{ass:validation} therefore imply that an accepted trajectory of length smaller than~$L^\star+1/k$ is found almost surely. Denote this event by~$E_k$. For every~$k$,~$\Pr(E_k)=1$, and countable subadditivity gives
\begin{equation}
    \Pr\!\left(\bigcap_{k=1}^{\infty}E_k\right)
    =1-\Pr\!\left(\bigcup_{k=1}^{\infty}E_k^c\right)
    \ge1-\sum_{k=1}^{\infty}\Pr(E_k^c)=1.
    \label{eq:app_countable_events}
\end{equation}
On this probability-one event, for every~$k$ there is a finite expansion layer~$n_k$ after which an accepted trajectory of length below~$L^\star+1/k$ has been found. Every accepted trajectory satisfies the original continuous collision and coverage constraints by Assumption~\ref{ass:validation} and Lemma~\ref{lem:certificate_soundness}, so~$L_n^{\mathrm{best}}\ge L^\star$. Since the best accepted trajectory is never discarded, the upper bound remains valid at every subsequent layer. Consequently,
\begin{equation}
    L^\star\le L_n^{\mathrm{best}}<L^\star+\frac{1}{k},
    \qquad n\ge n_k.
    \label{eq:app_squeeze_bound}
\end{equation}
Given any~$\varepsilon>0$, choose~$k$ with~$1/k<\varepsilon$. Then for all~$n\ge n_k$,~$0\le L_n^{\mathrm{best}}-L^\star<\varepsilon$ on the same probability-one event. This establishes~$L_n^{\mathrm{best}}\xrightarrow{\mathrm{a.s.}}L^\star$ and completes the proof.
\end{proof}
\bibliography{references}
\end{document}